\documentclass[10pt,twocolumn,letterpaper]{article}
\PassOptionsToPackage{hyphens}{url}
\usepackage{latexml}
\iflatexml
  \usepackage{authblk,amsmath,amssymb,graphicx,xcolor,booktabs,caption}
  \usepackage{multirow,tabularx,colortbl}
  \usepackage[numbers,sort&compress]{natbib}
\else
  \usepackage[pagenumbers]{cvpr}
  \usepackage{multirow}
\usepackage{tabularx}
\usepackage{colortbl}

\newcommand{\compactdisplayspacing}{%
  \setlength{\abovedisplayskip}{3pt}%
  \setlength{\belowdisplayskip}{3pt}%
  \setlength{\abovedisplayshortskip}{0pt}%
  \setlength{\belowdisplayshortskip}{3pt}%
}
\appto\normalsize{\compactdisplayspacing}
\AtBeginDocument{\compactdisplayspacing}
\AtBeginDocument{\raggedbottom}

\fi

\definecolor{cvprblue}{rgb}{0.21,0.49,0.74}
\usepackage[pagebackref,breaklinks,colorlinks,allcolors=cvprblue]{hyperref}
\hypersetup{
  pdftitle={Learning to Dynamically Ground Human Demonstrations for In-Context Robot Learning},
  pdfauthor={Qi Shao, Guangyan Chen, Pengyu Shen, Zichen Zhou, Xiaofan Li, Mingyu Zhang, Yi Yang, Yufeng Yue}
}

\title{Learning to Dynamically Ground Human Demonstrations\\for In-Context Robot Learning}
\iflatexml
  \providecommand{\thetitle}{Learning to Dynamically Ground Human Demonstrations for In-Context Robot Learning}
  \author[1]{Qi Shao}
  \author[1]{Guangyan Chen}
  \author[1]{Pengyu Shen}
  \author[1]{Zichen Zhou}
  \author[2]{Xiaofan Li}
  \author[1]{Mingyu Zhang}
  \author[1]{Yi Yang}
  \author[1]{Yufeng Yue}
  \affil[1]{Beijing Institute of Technology}
  \affil[2]{X SQUARE ROBOT}
\else
\author{%
  Qi Shao\textsuperscript{1}\quad
  Guangyan Chen\textsuperscript{1}\quad
  Pengyu Shen\textsuperscript{1}\quad
  Zichen Zhou\textsuperscript{1}\quad
  Xiaofan Li\textsuperscript{2}\quad
  Mingyu Zhang\textsuperscript{1}\\
  Yi Yang\textsuperscript{1}\quad
  Yufeng Yue\textsuperscript{1,\textdagger}\\[7pt]
  {\normalsize\textsuperscript{1}Beijing Institute of Technology\qquad
   \textsuperscript{2}X SQUARE ROBOT}\\[2pt]
  {\small\textsuperscript{\textdagger}Corresponding author}\\
  {\normalsize\url{https://ducksq-bit.github.io/DIG-website/}}
}

\makeatletter
\patchcmd{\@maketitle}{\vskip .375in}{\vskip .125in}{}{\PackageError{dig}{Could not adjust title spacing}{Check the title definition.}}
\patchcmd{\@maketitle}{\vspace*{24pt}}{\vspace*{8pt}}{}{\PackageError{dig}{Could not adjust author spacing}{Check the title definition.}}
\patchcmd{\@maketitle}{\vspace*{12pt}}{\vspace*{-12pt}}{}{\PackageError{dig}{Could not adjust teaser spacing}{Check the title definition.}}
\apptocmd{\@maketitle}{\begin{minipage}{\textwidth}
\centering
\includegraphics[width=\linewidth]{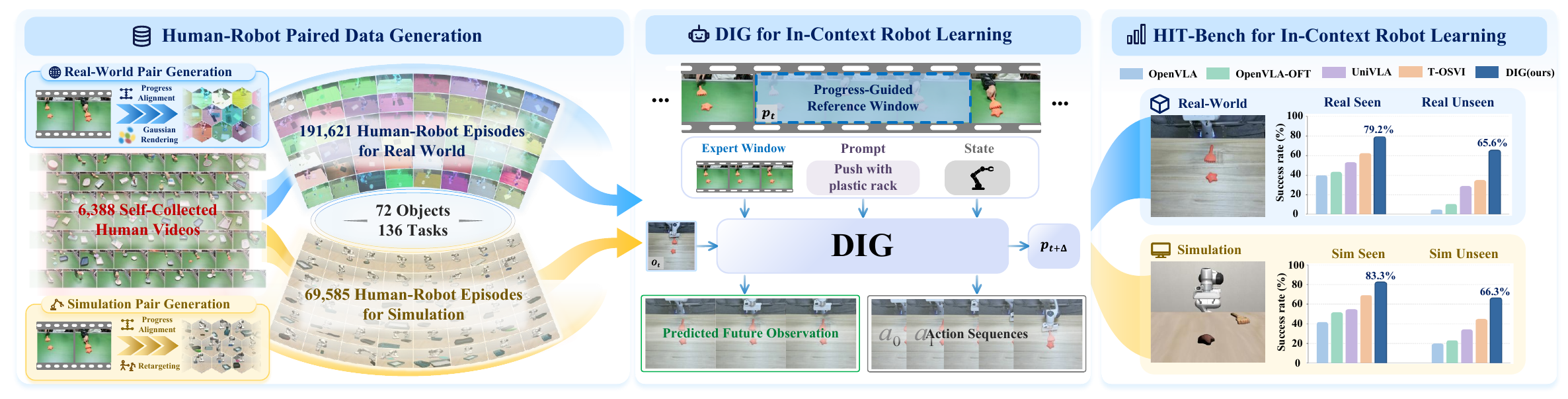}
\captionsetup{hypcap=false,skip=0pt}
\captionof{figure}{Overview of DIG.
Visually diverse human--robot demonstration pairs support training in simulation and the real world.
DIG predicts reference positions to dynamically update the demonstration window and guide action generation.
HIT-Bench provides unified evaluation on corresponding seen and unseen tasks in both settings.}
\label{fig:overview}
\end{minipage}
\par\vspace{4pt}
}{}{\PackageError{dig}{Could not insert teaser figure}{Check the title definition.}}
\makeatother
\fi

\begin{document}
\maketitle
\iflatexml
  \begin{center}
    Corresponding author: Yufeng Yue\par
    Project page: \url{https://ducksq-bit.github.io/DIG-website/}
  \end{center}
  \begin{minipage}{\textwidth}
\centering
\includegraphics[width=\linewidth]{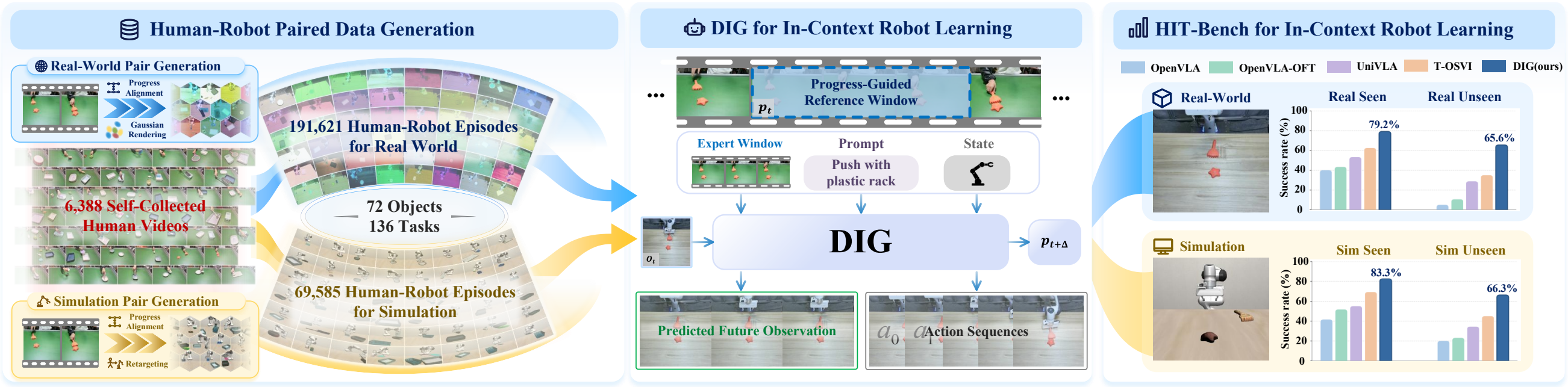}
\captionsetup{hypcap=false,skip=0pt}
\captionof{figure}{Overview of DIG.
Visually diverse human--robot demonstration pairs support training in simulation and the real world.
DIG predicts reference positions to dynamically update the demonstration window and guide action generation.
HIT-Bench provides unified evaluation on corresponding seen and unseen tasks in both settings.}
\label{fig:overview}
\end{minipage}
\par\vspace{4pt}

\fi
\begin{abstract}
Enabling robots to acquire new skills without extensive task-specific data collection and retraining is a central goal of general-purpose robotic manipulation.
In-context robot learning from a single human video offers a promising approach, but inadequate human--robot correspondences and redundant demonstration context limit its effectiveness.
To address these challenges, we propose Dynamic In-Context Grounding (DIG), a framework that grounds human demonstrations in robot execution.
Our data generation pipeline integrates motion retargeting, reference-based progress alignment, and 4D Gaussian scene rendering to generate visually diverse human--robot demonstrations with task and progress correspondences.
From self-collected 6,388 human videos, the pipeline generates 191,621 paired demonstrations that provide consistent supervision across visual variations to support robust in-context robot learning.
Building on this dataset, DIG learns to predict reference positions corresponding to subsequent robot states.
These predictions dynamically update a local demonstration window, providing stage-relevant context for action generation as execution progresses.
We further introduce the Human-to-Robot In-Context Transfer Benchmark (HIT-Bench), unifying simulation and real-world evaluation with shared tasks, corresponding objects, and source human demonstrations.
Seen and unseen task evaluations jointly assess task generalization and skill transfer across visual and embodiment differences.
Experiments show absolute success-rate gains over the strongest baseline of 21.3\% in simulation and 30.6\% in the real world on tasks unseen during training.
\end{abstract}

\section{Introduction}
\label{sec:intro}

Developing robots that manipulate diverse objects across tasks and environments remains a central goal of robotics research.
Advances in vision–language foundation models~\cite{bai2025qwen3vl,kimiteam2026k25,deng2025bagel,an2025llavaonevision15,yu2025minicpmv45} have driven the development of vision–language–action (VLA) models~\cite{kim2025openvla,black2025pi0,black2025pi05,qu2025spatialvla,fan2026interleave,nvidia2025gr00t,gemini2025robotics,wang2026univla}, whose capabilities have expanded through training on large-scale robot datasets~\cite{khazatsky2024droid,mees2022calvin,walke2023bridgedata,wu2025robomind,bu2025agibot}.
However, performance on tasks outside the training distribution remains limited, and adaptation typically requires additional task-specific data and further training.
This reliance on data collection and retraining hinders learning new manipulation tasks.

To address this bottleneck, prior work~\cite{dasari2021transformers,zhou2026zerowam} has introduced in-context learning~\cite{min2022rethinking,garg2022transformers,dong2024survey} into robot learning, using human demonstration videos, which are easy to acquire and contain rich information about manipulation actions, as task context.
Conditioned on these videos, policies infer the intended behavior and adapt their execution without test-time parameter updates.
Existing methods~\cite{dasari2021transformers,zhou2026zerowam} typically condition action generation on an entire demonstration or uniformly sampled segments.
However, learning from human videos requires grounding demonstrations in robot execution across visual and embodiment differences and dynamically selecting relevant demonstration segments as execution unfolds.
Meeting these requirements remains challenging for the following reasons:

{\bf(1) Scarcity of aligned, visually diverse human–robot demonstration pairs limits human-to-robot grounding.} Existing paired human–robot datasets~\cite{xiao2026h2rbench,li2026watchact,shah2026mimicdroid,gu2026monkey} remain limited in scale, while pairing demonstrations from separate datasets can yield weak task correspondence.
Even when demonstrations are collected~\cite{jain2024vid2robot,zhou2026imitatorgame} or synthesized~\cite{xie2026human2robot,li2025h2r,ci2025h2rgrounder} for the same task, execution-speed differences can cause progress mismatches, and visual diversity often remains limited.
Our efficient, scalable pipeline generates visually diverse human–robot data aligned at both the task and progress levels.
Motion retargeting converts human demonstrations into robot executions of the same tasks, while reference-based progress alignment establishes temporal correspondences.
Using 3D Gaussian Splatting~\cite{kerbl2023gaussian,yang2025robosplat}, the pipeline renders 4D manipulation scenes with visual variations while preserving shared progress annotations, providing consistent supervision for robust in-context learning.
The pipeline generates 191,621 progress-aligned, visually diverse human–robot demonstration pairs from 6,388 self-collected human videos covering 72 objects and 136 tasks.

{\bf(2) Redundant demonstration context limits effective in-context robot learning.} Existing methods~\cite{dasari2021transformers,zhou2026zerowam} typically condition policies on representations of entire demonstrations or uniformly sampled frames.
Under a limited context budget, these representations may retain information unrelated to the current execution stage while insufficiently capturing relevant interaction details.
To address this limitation, we train a dynamic demonstration selection mechanism on the progress-aligned human–robot pairs generated by our pipeline.
Given robot observations and a local demonstration window, the model predicts the reference position corresponding to the subsequent execution state.
This prediction updates the reference window, dynamically grounding human demonstrations in robot execution and providing stage-relevant context for action generation.

{\bf(3) Limited support for jointly evaluating task generalization and cross-domain human-to-robot skill transfer in existing benchmarks.} Some benchmarks~\cite{zhou2026imitatorgame,xiao2026h2rbench} introduce variations in object layouts, appearances, and affordances while maintaining closely matched viewing conditions between human demonstrations and robot execution.
Others~\cite{gu2026monkey} consider a narrow range of tasks and objects, restricting evaluation of generalization beyond the training distribution.
These settings leave an important capability insufficiently assessed: learning from human demonstrations recorded in different environments and transferring the demonstrated skills to diverse robot manipulation tasks.
We therefore introduce the Human-to-Robot In-Context Transfer Benchmark (HIT-Bench), a unified benchmark spanning simulation and real-world environments.
The two settings share tasks and corresponding objects, with training data generated from the same demonstrations in our self-collected human video dataset introduced above.
For real-world evaluation, policies are trained on the Gaussian-rendered human--robot demonstration pairs introduced above.
For simulation evaluation, the same generation pipeline is transferred to robosuite~\cite{liu2023libero,zhu2020robosuite} to produce 69,585 paired demonstrations for training.
Both settings include seen and unseen tasks to assess execution on familiar tasks and generalization to held-out tasks.
Human reference videos exhibit substantial visual and embodiment differences from robot execution, supporting joint evaluation of task generalization and human-to-robot skill transfer.

Building on the above analysis, we propose Dynamic In-Context Grounding (DIG), a framework that integrates paired data generation, dynamic demonstration grounding, and systematic evaluation (Fig.~\ref{fig:overview}).
First, our efficient and scalable pipeline generates large-scale, visually diverse paired human–robot demonstration data for training.
Second, the model predicts reference positions corresponding to subsequent execution states and uses these predictions to update a local demonstration window.
This dynamic selection provides stage-relevant context for action generation as robot execution progresses.
Finally, HIT-Bench uses our self-collected human videos and corresponding tasks and objects for unified simulation and real-world evaluation of task generalization and cross-domain skill transfer.
On tasks unseen during training, DIG improves absolute success rates over the strongest baseline by 21.3\% in simulation and 30.6\% in the real world.

Our main contributions can be summarized as follows:
(1) A scalable pipeline for generating visually diverse human–robot demonstrations aligned at both the task and progress levels.
(2) A dynamic demonstration grounding mechanism that uses predicted reference positions to update the demonstration window and guide action generation.
(3) HIT-Bench, a unified simulation and real-world benchmark with corresponding tasks and objects for evaluating task generalization and cross-domain human-to-robot skill transfer.

\section{Related work}
\label{sec:related}

\subsection{Vision Language Action Models}

Vision–language–action (VLA) models~\cite{kim2025openvla,black2025pi0,black2025pi05,qu2025spatialvla,fan2026interleave,nvidia2025gr00t,gemini2025robotics,zitkovich2023rt2} extend pretrained vision–language models to robotic control, transferring visual representations and semantic knowledge to action prediction.
Early approaches formulate actions as discrete tokens: RT-2~\cite{zitkovich2023rt2} quantizes continuous actions and jointly fine-tunes on robot trajectories and web-scale vision–language data.
OpenVLA~\cite{kim2025openvla} adopts a similar tokenization strategy and trains on Open X-Embodiment data~\cite{oneill2024openx} to support adaptation across robot platforms.
Another line of work integrates dedicated action modules with pretrained vision–language backbones to model continuous actions.
Specifically, $\pi_0$~\cite{black2025pi0} introduces a flow-matching action expert for generating action chunks, while GR00T N1~\cite{nvidia2025gr00t} uses a diffusion transformer trained through flow matching on heterogeneous robot, human-video, and synthetic data.
These models advance generalist robot control, but learning skills beyond the training distribution without further policy training remains challenging.

\subsection{In-Context Robot Learning from Video Demonstrations}

In-context robot learning uses demonstrations as task context without test-time parameter updates.
Related early approaches, MIL~\cite{finn2017oneshot} and DAML~\cite{yu2018daml}, instead adapt through demonstration-based gradient updates.
T-OSVI~\cite{dasari2021transformers}, MOSAIC~\cite{mandi2022towards}, and Vid2Robot~\cite{jain2024vid2robot} directly condition actions on visual demonstrations, using attention and auxiliary objectives for dynamics learning or temporal and cross-embodiment alignment.
AWDA~\cite{chang2023oneshot} and OSVI-WM~\cite{goswami2025osvi} connect demonstration understanding to execution through waypoint prediction, using motion primitives and world-model-guided trajectories, respectively.
Zero-WAM~\cite{zhou2026zerowam} further couples video understanding with control, learning from human video prompts through in-context future chunk prediction.
WAM-TTT~\cite{feng2026wamttt} takes a distinct approach, updating lightweight memory parameters through self-supervised video prediction at test time.
Our work focuses on stage-relevant demonstration selection, dynamically retrieving a progress-aligned local window to reduce redundant context while preserving fine-grained visual cues without test-time parameter updates.

\subsection{Paired Human--Robot Datasets and Benchmarks}

Paired human–robot demonstrations provide cross-embodiment supervision for learning from human videos.
Human2Robot~\cite{xie2026human2robot} collects the H\&R dataset through calibrated VR teleoperation, whereas H2R~\cite{li2025h2r} and H2R-Grounder~\cite{ci2025h2rgrounder} reduce paired collection requirements through visual synthesis and human-to-robot video translation.

For evaluation, RoboReel~\cite{gu2026monkey} pairs real human videos with simulated robot tasks spanning visual distractions, temporal horizons, and precision requirements.
The Imitator Game~\cite{zhou2026imitatorgame} introduces IG-10K and evaluates intent-level imitation across changes in spatial layouts, object instances, and functional substitutions.
Our work combines visually diverse, progress-aligned data generation with HIT-Bench to evaluate human-to-robot learning on seen and unseen tasks across visual and embodiment differences.

\section{Method}
\label{sec:method}

\begin{figure*}[t]
\centering
\includegraphics[width=\textwidth]{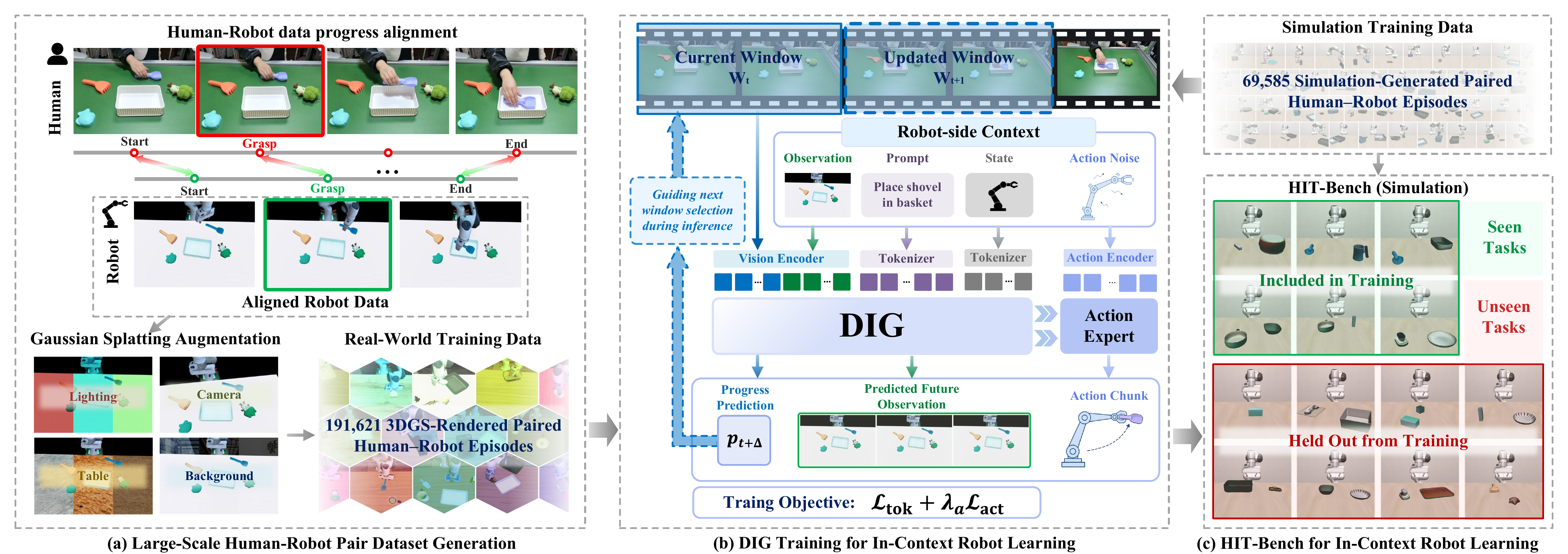}
\captionsetup{skip=0pt}
\caption{Illustration of DIG.
(a) Human--robot progress alignment and dynamic scene reconstruction produce visually diverse paired demonstrations.
(b) DIG jointly learns future-observation prediction, reference-position prediction, and action generation, using predicted reference positions to update the demonstration window during execution.
(c) HIT-Bench evaluates human-video-conditioned robot learning on seen and unseen tasks.}
\label{fig:dig_framework}
\end{figure*}

Figure~\ref{fig:dig_framework} presents an overview of DIG, including paired data generation, dynamic demonstration grounding, and the HIT-Bench benchmark.

\subsection{Paired Human--Robot Data Generation}
\label{sec:paired_data}

Our pipeline combines motion retargeting, reference-based progress alignment, dynamic scene reconstruction, and visual augmentation to pair human videos with robot observations, actions, and task progress.
These pairs provide action supervision and temporal correspondences for demonstration selection.

\textbf{Hand-to-End-Effector Motion Retargeting.}
Human hand motion is mapped to a robot end-effector pose trajectory using the reconstructed hand--object geometry.
The hand motion is represented by a sequence of 3D keypoints $\{\mathbf J_t\}$ estimated with HaMeR~\cite{pavlakos2024reconstructing}, where $\mathbf J_t\in\mathbb R^{21\times3}$.
The manipulated object's mesh is reconstructed with TRELLIS~\cite{xiang2025structured} and used by FoundationPose~\cite{wen2023foundationpose} to track its 6-DoF pose.
Expressed in a common coordinate system, the hand keypoints and object poses specify their spatial relationship throughout the demonstration.
An initial end-effector trajectory is derived from the hand keypoints, with grasp centers defined by the midpoints between the thumb and index fingertips.
To accommodate the geometric differences between the human hand and a parallel-jaw gripper, candidate grasp poses are sampled around the initial configuration.
For each pose $\mathbf T\in SE(3)$, we count object points inside the jaw opening and intersecting the gripper body:
\begin{equation}
\begin{aligned}
 n_{\mathrm{in}}(\mathbf T)
 &= \sum_{\mathbf x\in\mathcal P_O}
 \mathbf 1[\mathbf x\in\mathcal B_{\mathrm{in}}(\mathbf T)],\\
 n_{\mathrm{col}}(\mathbf T)
 &= \sum_{\mathbf x\in\mathcal P_O}
 \mathbf 1[\mathbf x\in\mathcal B_{\mathrm{body}}(\mathbf T)].
\end{aligned}
\label{eq:grasp_geometry}
\end{equation}
where $\mathcal P_O$ is the object point cloud, and $\mathcal B_{\mathrm{in}}(\mathbf T)$ and $\mathcal B_{\mathrm{body}}(\mathbf T)$ are the jaw-opening and gripper-body volumes at pose $\mathbf T$.
Candidates are retained only if $n_{\mathrm{in}}(\mathbf T)>\tau_{\mathrm{in}}$ and $n_{\mathrm{col}}(\mathbf T)=0$, where $\tau_{\mathrm{in}}$ is a point-count threshold.
Selection favors larger enclosed point counts and, for similar counts, smaller orientation deviations from the initial grasp.
Before grasping, the approach trajectory is adjusted to the refined grasp pose and smoothed.
During manipulation, a rigid, no-slip grasp keeps the end-effector--object relative pose constant.
Let ${}^{A}\mathbf T_B\in SE(3)$ denote the rigid transformation from frame $B$ to frame $A$.
The grasp pose and tracked object motion determine the trajectory:
\begin{equation}
\begin{aligned}
 {}^{O}\mathbf T_E^{*}
 &= \left({}^{W}\mathbf T_O(t_g)\right)^{-1}
 {}^{W}\mathbf T_E^{*}(t_g),\\
 {}^{W}\mathbf T_E(t)
 &= {}^{W}\mathbf T_O(t)\,{}^{O}\mathbf T_E^{*},\quad t\in\mathcal T_g.
\end{aligned}
\label{eq:object_relative_motion}
\end{equation}
Here, $W$, $O$, and $E$ denote the world, object, and end-effector frames, respectively.
The grasp instant is $t_g$, and $\mathcal T_g$ denotes the interval over which the grasp is maintained.
The tracked object poses are resampled onto the robot execution timeline to obtain the corresponding end-effector targets.

\textbf{Reference-Based Progress Alignment.}
Robot--robot and human--robot alignment use a common reference video for each task and the same geometric criterion.
Each sequence is partitioned at the grasp frame, which is constrained to match the reference grasp frame exactly.
The interaction distance $d_e(t)$, for embodiment $e\in\{H,R\}$, measures the closest-point separation between the gripper and the manipulated object before grasping.
After grasping, it measures the separation between the grasped object and the target object.
Human hands are represented by their mapped gripper geometry, with all distances evaluated at a common metric scale.
For an $N_e$-frame demonstration, alignment and progress are defined as
\begin{equation}
\begin{aligned}
 \phi_e^*&=\arg\min_{\phi\in\Phi_e}
 \sum_{t=0}^{N_e-1}\left[d_e(t)-d_{\mathrm{ref}}\!\left(\phi(t)\right)\right]^2,\\
 p_e(t)&=\frac{\phi_e^*(t)+1}{N_{\mathrm{ref}}}.
\end{aligned}
\label{eq:reference_progress}
\end{equation}
Here, $N_{\mathrm{ref}}$ is the reference length, and frame indices start at zero.
The set $\Phi_e$ contains nondecreasing, phase-preserving frame mappings satisfying $\phi(g_e)=g_{\mathrm{ref}}$, where $g_e$ and $g_{\mathrm{ref}}$ denote the grasp frames.

\textbf{Dynamic Gaussian Scene Reconstruction.}
We reconstruct a time-varying robot--object scene using 3D Gaussian splatting~\cite{kerbl2023gaussian}, driven by the tracked object motion and retargeted robot trajectory.
Object meshes provide the corresponding Gaussian assets, while robot geometry provides Gaussian representations for individual links.
Motion planning and robot execution convert the end-effector targets into joint trajectories $\mathbf q_s$.
At robot frame $s$, we compose the scene in the world coordinate system as
\begin{equation}
\begin{aligned}
\mathcal G_s ={}& \mathcal G_{\mathrm{bg}}
 \cup\bigcup_j {}^{W}\mathbf T_{O_j}(s)\cdot\mathcal G_{O_j}\\
 &\cup\bigcup_{\ell}
 {}^{W}\mathbf T_{R_\ell}(\mathbf q_s)\cdot\mathcal G_{R_\ell},
\end{aligned}
\label{eq:dynamic_gaussian_scene}
\end{equation}
where $\mathcal G_{\mathrm{bg}}$, $\mathcal G_{O_j}$, and $\mathcal G_{R_\ell}$ represent the background, object $j$, and robot link $\ell$, respectively.
Link transformations follow the robot's forward kinematics, and each rigid transformation updates the Gaussian centers and covariance orientations.
The resulting 4D sequence $\{\mathcal G_s\}$ supports repeated rendering of the same robot--object trajectory under different visual conditions.

\textbf{Diversified Paired Demonstration Generation.}
The reconstructed 4D scenes support three augmentation types: (i) \emph{camera viewpoint}, using varied rendering poses; (ii) \emph{scene appearance}, using different table and background textures; and (iii) \emph{photometric variation}, applying random scaling, offsets, and noise to Gaussian colors.
These augmentations preserve robot trajectories and progress labels, and each rendered sequence is paired with its source human demonstration.
The pipeline generates 191,621 human--robot demonstration pairs from self-collected 6,388 human videos spanning 72 objects and 136 tasks.

\subsection{Dynamic In-Context Grounding}
\label{sec:progress_imitation}

DIG adopts Emu3~\cite{emu3team2024next} as its backbone, which unifies text, images, and videos as discrete token sequences within a single autoregressive transformer.
This unified architecture supports joint modeling of human demonstrations, robot observations, and language instructions.
Given a human demonstration $V^H$, the policy conditions on a local demonstration window, robot observations $\mathbf o_t$, proprioceptive state $\mathbf s_t$, and an optional instruction $c$.
The backbone predicts future-observation tokens and the corresponding frame index within the demonstration window.
Its fused multi-layer representations condition a diffusion transformer action expert to generate an action chunk $\mathbf A_t=(\mathbf a_t,\ldots,\mathbf a_{t+h-1})$, where $h$ denotes the prediction horizon.

\textbf{Dynamic Demonstration Grounding.}
During training, the shared progress coordinate in Sec.~\ref{sec:paired_data} provides supervision for establishing human--robot correspondences across execution-speed differences.
For an action chunk spanning robot frames $t$ to $t+h$, the corresponding human anchors are
\begin{equation}
 j_u=\arg\min_{0\leq j<N_H}\left|p_H(j)-p_R(u)\right|,
 \quad u\in\{t,t+h\}.
\label{eq:demonstration_anchor}
\end{equation}
A local window $\mathcal W_t=\{I^H_{r_{t,k}}\}_{k=0}^{K-1}$ contains $K$ ordered samples, where $r_{t,k}$ indexes the original demonstration.
During construction, a position $\kappa\in\{0,\ldots,K-2\}$ is sampled, and the anchors are placed at $r_{t,\kappa}=j_t$ and $r_{t,\kappa+1}=j_{t+h}$.
Remaining positions are filled by sampling backward and forward with randomized temporal intervals and clipping indices to the video boundaries.
The current anchor is further perturbed within a local progress range bounded by neighboring samples, preserving temporal order.
These variations decouple the training target from fixed window positions or temporal spacing.
The target index $k_t^*=\kappa+1$ identifies the window sample corresponding to the robot state after the action chunk.
The current configuration uses $K=4$ temporal samples with two-view visual inputs.

At inference, the window initially samples $K$ frames from the demonstration's beginning at a fixed interval.
The predicted within-window index $\hat{k}_t$ maps to the original frame $\hat{j}_{t+h}=r_{t,\hat{k}_t}$.
After each action chunk, the window is recentered around this frame with boundary adjustments, dynamically updating the reference context without ground-truth progress annotations.

\textbf{Predictive Multimodal Representation.}
A frozen visual tokenizer encodes the demonstration window and robot observations for a pretrained autoregressive transformer, together with instruction tokens and discretized proprioceptive state.
Future-observation slots contain current-observation tokens and are supervised with actual future tokens.
The backbone predicts $k_t^*$ after these slots, coupling visual prediction with demonstration-frame prediction.
For the resulting input sequence $\widetilde{\mathbf x}$, the weighted token objective is
\begin{equation}
 \mathcal L_{\mathrm{tok}}
 =-\frac{1}{|\mathcal S|}\sum_{i\in\mathcal S}
 w_i\log P_\theta(y_i\mid\widetilde{\mathbf x}_{<i}),
\label{eq:token_prediction_objective}
\end{equation}
where $\mathcal S$ contains supervised positions, $y_i$ denotes the target token, and $w_i$ is its type-dependent weight.
Frame-index prediction receives greater weight than visual prediction.

\begin{table*}[!t]
\centering
\caption{Simulation success rates (\%) on HIT-Bench. \colorbox{green!15}{Seen} and \colorbox{red!15}{Unseen} task headers are shaded; best results are \textbf{bold}. $^\dagger$Original reference-video sampling with replaced visual and action prediction modules.}
\label{tab:sim_success_rates}
\begingroup
\small
\setlength{\tabcolsep}{2pt}
\renewcommand{\arraystretch}{1.0}
\renewcommand{\tabularxcolumn}[1]{m{#1}}
\begin{tabularx}{\textwidth}{@{}>{\centering\arraybackslash}m{0.14\textwidth}*{6}{>{\centering\arraybackslash}X}>{\centering\arraybackslash}m{0.09\textwidth}@{}}
\toprule
Methods & \cellcolor{green!15}\shortstack[c]{Beat\\drum} & \cellcolor{green!15}\shortstack[c]{Pick\\shovel} & \cellcolor{green!15}\shortstack[c]{Stir\\bowl} & \cellcolor{green!15}\shortstack[c]{Wipe\\plate} & \cellcolor{green!15}\shortstack[c]{Pour bowl\\to bowl} & \cellcolor{green!15}\shortstack[c]{Drag shovel\\to cup} & \cellcolor{green!15}Overall \\
\midrule
OpenVLA & 50.0 & 45.0 & 35.0 & 20.0 & 15.0 & 85.0 & 41.6 \\
OpenVLA-OFT & 80.0 & 40.0 & 45.0 & 40.0 & 40.0 & 65.0 & 51.7 \\
UniVLA & 65.0 & 70.0 & 25.0 & 55.0 & 50.0 & 65.0 & 55.0 \\
T-OSVI$^\dagger$ & 85.0 & 80.0 & \textbf{55.0} & 40.0 & 65.0 & 90.0 & 69.2 \\
\textbf{Ours} & \textbf{90.0} & \textbf{100.0} & 50.0 & \textbf{80.0} & \textbf{85.0} & \textbf{95.0} & \textbf{83.3} \\
\midrule
\end{tabularx}
\par\nointerlineskip
\begin{tabularx}{\textwidth}{@{}>{\centering\arraybackslash}m{0.14\textwidth}*{8}{>{\centering\arraybackslash}X}>{\centering\arraybackslash}m{0.09\textwidth}@{}}
Methods & \cellcolor{red!15}\shortstack[c]{Pour bowl\\to plate} & \cellcolor{red!15}\shortstack[c]{Close\\basket} & \cellcolor{red!15}\shortstack[c]{Flip\\block} & \cellcolor{red!15}\shortstack[c]{Pick\\car} & \cellcolor{red!15}Push & \cellcolor{red!15}\shortstack[c]{Stack\\block} & \cellcolor{red!15}\shortstack[c]{Stir\\plate} & \cellcolor{red!15}\shortstack[c]{Wipe\\tray} & \cellcolor{red!15}Overall \\
\midrule
OpenVLA & 65.0 & 20.0 & 15.0 & 25.0 & 0.0 & 5.0 & 25.0 & 5.0 & 20.0 \\
OpenVLA-OFT & 45.0 & 15.0 & 40.0 & 35.0 & 0.0 & 5.0 & 40.0 & 5.0 & 23.1 \\
UniVLA & 40.0 & 55.0 & 15.0 & 25.0 & 0.0 & 45.0 & 50.0 & 45.0 & 34.4 \\
T-OSVI$^\dagger$ & \textbf{70.0} & \textbf{75.0} & 10.0 & 60.0 & 0.0 & 40.0 & 45.0 & 60.0 & 45.0 \\
\textbf{Ours} & 55.0 & \textbf{75.0} & \textbf{65.0} & \textbf{80.0} & \textbf{55.0} & \textbf{55.0} & \textbf{60.0} & \textbf{85.0} & \textbf{66.3} \\
\bottomrule
\end{tabularx}
\par
\endgroup
\par\vspace{6pt}
\begin{minipage}{\textwidth}
\centering
\includegraphics[width=\textwidth]{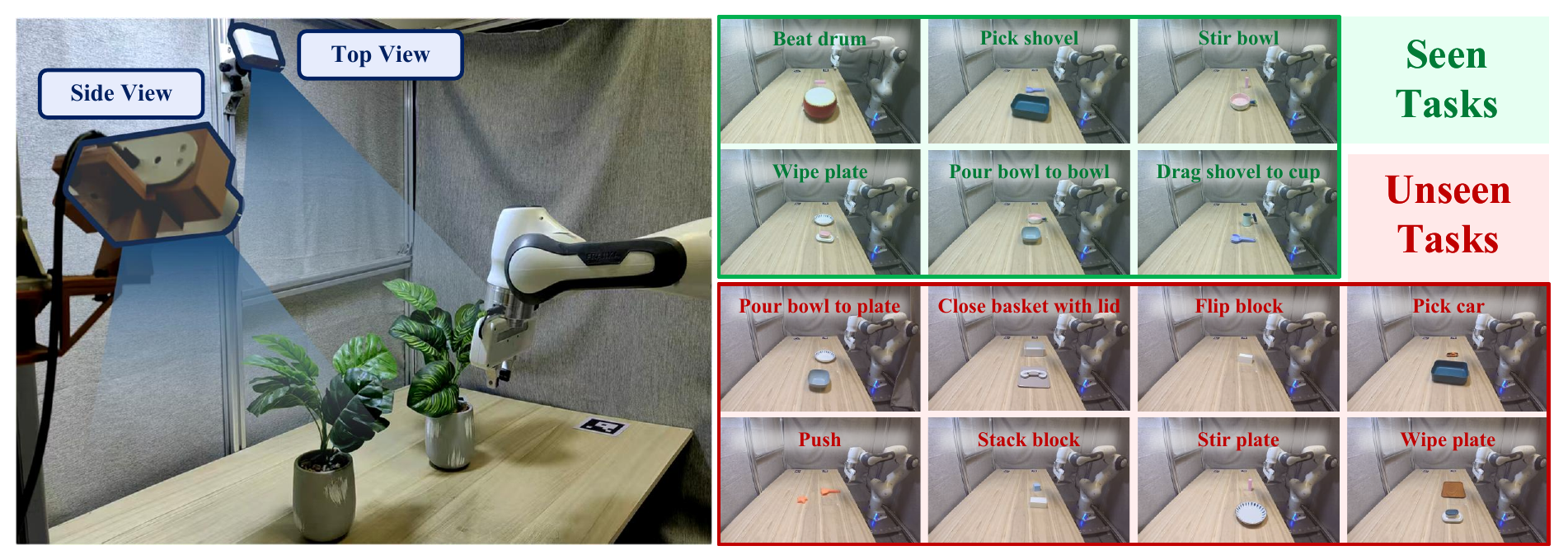}
\captionsetup{hypcap=false,skip=0pt}
\captionof{figure}{HIT-Bench real-world setup with top and side camera views, six seen (green) tasks, and eight unseen (red) tasks.}
\label{fig:real_exp_setup}
\end{minipage}

\end{table*}

\textbf{Multi-Layer Action Conditioning.}
Hidden states from selected backbone layers are fused to condition the action expert:
\begin{equation}
 \mathbf F_t=\operatorname{Linear}\!\left(
 \operatorname{Concat}_{\ell\in\mathcal L}\mathbf H_t^{(\ell)}
 \right),
\label{eq:multilayer_action_conditioning}
\end{equation}
where $\mathbf H_t^{(\ell)}$ denotes layer-$\ell$ representations and $\mathcal L=\{11,22,32\}$ uses one-based numbering.
Current- and future-observation slots supply visual features $\mathbf F_t^v$, while instruction slots supply text features $\mathbf F_t^c$.
An action transformer attends to these features and a projected state token to predict clean actions from a noisy chunk:
\begin{equation}
\begin{aligned}
 \mathbf A_t^\tau&=(1-\tau)\boldsymbol\epsilon+\tau\mathbf A_t,
 \quad\boldsymbol\epsilon\sim\mathcal N(\mathbf0,\mathbf I),\\
 \widehat{\mathbf A}_t
 &=f_\omega(\mathbf A_t^\tau,\tau,\mathbf s_t,
 \mathbf F_t^v,\mathbf F_t^c),\\
 \mathcal L_{\mathrm{act}}
 &=\mathbb E\!\left[
 \frac{\|\widehat{\mathbf A}_t-\mathbf A_t\|_F^2}{h d_a}
 \right].
\end{aligned}
\label{eq:clean_action_prediction}
\end{equation}
Here, $\tau\in[0,1)$ is the sampled noise level, and $d_a$ is the action dimension.
The backbone and action expert are jointly optimized with $\mathcal L_{\mathrm{tok}}+\lambda_a\mathcal L_{\mathrm{act}}$, where $\lambda_a$ balances the two objectives.
At inference, actions are generated from Gaussian noise conditioned on the fused features, without decoding future images.

\subsection{HIT-Bench: A Benchmark for One-Shot In-Context Robot Learning}
\label{sec:hit_bench}

HIT-Bench is a unified benchmark for evaluating one-shot in-context robot learning in simulation and real-world environments.
Implemented in robosuite~\cite{liu2023libero,zhu2020robosuite}, its simulation component uses independently designed manipulation tasks and object assets reconstructed from their physical counterparts.
The simulation and real-world settings share task definitions and object identities across their corresponding training and evaluation splits.
Both training datasets use the same source demonstrations from our self-collected human video dataset (Sec.~\ref{sec:paired_data}).
The pipeline generates training pairs through Gaussian rendering for real-world deployment and simulator-based execution and rendering for simulation, producing 69,585 simulation pairs.
The benchmark covers pick-and-place, pouring, stirring, wiping, stacking, flipping, and tool-mediated manipulation.
Seen and unseen task splits assess familiar-task execution and generalization to held-out tasks in both settings.
Each evaluation task is specified by a single human reference video and an accompanying task description, with policy parameters fixed throughout evaluation.
Substantial visual and embodiment differences between human demonstrations and robot execution further require skill transfer across these differences.

\section{Experiments}
\label{sec:experiments}

We conduct experiments to address the following questions:

\noindent\textbf{Q1:} Can DIG learn new manipulation skills from a single human demonstration video?

\noindent\textbf{Q2:} How much more efficient is the proposed pipeline than manual collection, and how effective are the generated data for in-context robot learning?

\noindent\textbf{Q3:} Does training on visually diverse generated data improve the robustness of human-demonstration-guided robot execution under changing visual conditions?

\noindent\textbf{Q4:} Does dynamic demonstration windowing improve policy performance under temporal misalignment between demonstrations and robot execution?

\begin{table*}[!t]
\centering
\caption{Real-world success rates (\%) on HIT-Bench. \colorbox{green!15}{Seen} and \colorbox{red!15}{Unseen} task headers are shaded; best results are \textbf{bold}. $^\dagger$Original reference-video sampling with replaced visual and action prediction modules.}
\label{tab:real_success_rates}
\begingroup
\small
\setlength{\tabcolsep}{2pt}
\renewcommand{\arraystretch}{1.0}
\renewcommand{\tabularxcolumn}[1]{m{#1}}
\begin{tabularx}{\textwidth}{@{}>{\centering\arraybackslash}m{0.14\textwidth}*{6}{>{\centering\arraybackslash}X}>{\centering\arraybackslash}m{0.09\textwidth}@{}}
\toprule
Methods & \cellcolor{green!15}\shortstack[c]{Beat\\drum} & \cellcolor{green!15}\shortstack[c]{Pick\\shovel} & \cellcolor{green!15}\shortstack[c]{Stir\\bowl} & \cellcolor{green!15}\shortstack[c]{Wipe\\plate} & \cellcolor{green!15}\shortstack[c]{Pour bowl\\to bowl} & \cellcolor{green!15}\shortstack[c]{Drag shovel\\to cup} & \cellcolor{green!15}Overall \\
\midrule
OpenVLA & 65.0 & 55.0 & 30.0 & 15.0 & 25.0 & 50.0 & 40.0 \\
OpenVLA-OFT & 60.0 & 70.0 & 40.0 & 15.0 & 20.0 & 55.0 & 43.3 \\
UniVLA & 70.0 & 50.0 & 40.0 & 55.0 & 30.0 & 75.0 & 53.3 \\
T-OSVI$^\dagger$ & 75.0 & 80.0 & 45.0 & 50.0 & 45.0 & 80.0 & 62.5 \\
\textbf{Ours} & \textbf{85.0} & \textbf{90.0} & \textbf{50.0} & \textbf{75.0} & \textbf{85.0} & \textbf{90.0} & \textbf{79.2} \\
\midrule
\end{tabularx}
\par\nointerlineskip
\begin{tabularx}{\textwidth}{@{}>{\centering\arraybackslash}m{0.14\textwidth}*{8}{>{\centering\arraybackslash}X}>{\centering\arraybackslash}m{0.09\textwidth}@{}}
Methods & \cellcolor{red!15}\shortstack[c]{Pour bowl\\to plate} & \cellcolor{red!15}\shortstack[c]{Close\\basket} & \cellcolor{red!15}\shortstack[c]{Flip\\block} & \cellcolor{red!15}\shortstack[c]{Pick\\car} & \cellcolor{red!15}Push & \cellcolor{red!15}\shortstack[c]{Stack\\block} & \cellcolor{red!15}\shortstack[c]{Stir\\plate} & \cellcolor{red!15}\shortstack[c]{Wipe\\tray} & \cellcolor{red!15}Overall \\
\midrule
OpenVLA & 0.0 & 0.0 & 0.0 & 5.0 & 0.0 & 10.0 & 15.0 & 10.0 & 5.0 \\
OpenVLA-OFT & 15.0 & 5.0 & 5.0 & 15.0 & 0.0 & 10.0 & 20.0 & 15.0 & 10.6 \\
UniVLA & \textbf{45.0} & 30.0 & 30.0 & 25.0 & 0.0 & 30.0 & 35.0 & 35.0 & 28.8 \\
T-OSVI$^\dagger$ & 30.0 & 55.0 & 15.0 & 70.0 & 0.0 & 20.0 & 55.0 & 35.0 & 35.0 \\
\textbf{Ours} & \textbf{45.0} & \textbf{65.0} & \textbf{70.0} & \textbf{85.0} & \textbf{50.0} & \textbf{45.0} & \textbf{90.0} & \textbf{75.0} & \textbf{65.6} \\
\bottomrule
\end{tabularx}
\par
\endgroup
\par\vspace{6pt}
\begin{minipage}{\textwidth}
\centering
\includegraphics[width=\textwidth]{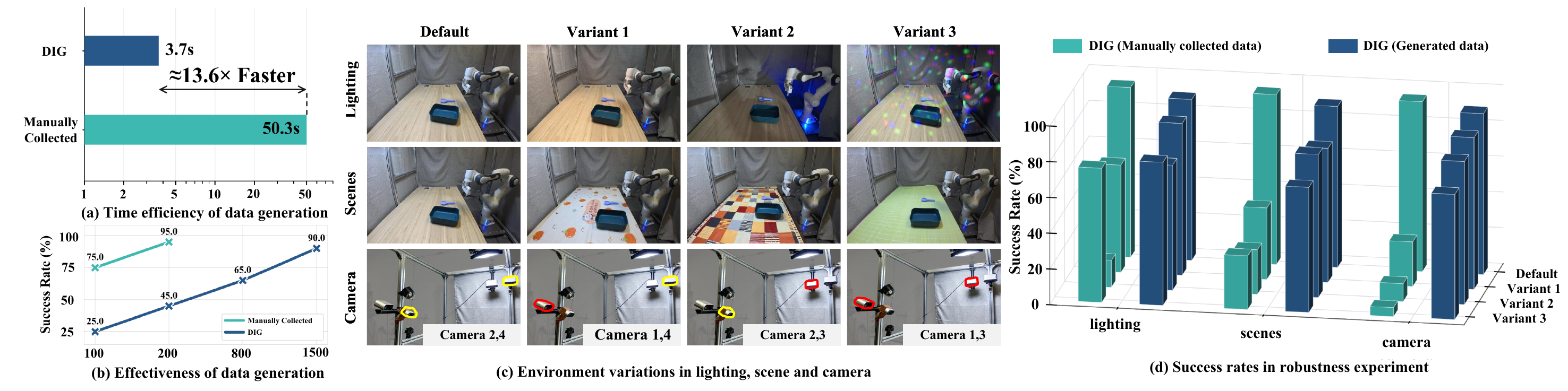}
\captionsetup{hypcap=false,skip=0pt}
\captionof{figure}{Data generation and robustness evaluation.
(a) Average collection and generation time per demonstration.
(b) Policy success rates versus training set size for manually collected and generated data.
(c) Lighting, scene, and camera-viewpoint variations.
(d) Policy success rates under these visual variations.}
\label{fig:data_robustness}
\end{minipage}

\end{table*}

\subsection{One-Shot In-Context Robot Learning}
\label{sec:unseen_task_learning}

To answer \textbf{Q1}, we evaluate one-shot in-context robot learning in both settings of HIT-Bench, emphasizing skill acquisition for unseen tasks.

\begingroup
\spaceskip=2.4pt plus 1.25pt minus 1pt
\textbf{Experiment setup.}
HIT-Bench evaluation covers six seen and eight unseen tasks.
Seen tasks assess policy performance on tasks represented in the training data, while unseen tasks evaluate the ability to acquire new manipulation skills from a single human demonstration.
The seen tasks are beating a drum, placing a shovel in a basket, stirring a bowl, wiping a plate, pouring sauce between bowls, and dragging a shovel toward a cup.
The unseen tasks are pouring sauce from a bowl onto a plate, placing a lid in a gray basket, flipping a block, placing a toy car in a basket, pushing a plastic starfish with a plastic rack, stacking blocks, stirring a plate, and wiping a storage tray.
Real-world evaluation uses a Franka Emika robot arm~\cite{haddadin2022franka} with the same tasks and seen/unseen split (Fig.~\ref{fig:real_exp_setup}).
Each method is evaluated over 20 trials per task in both simulation and real-world settings.

\endgroup
\textbf{Baselines.}
Our method is compared with four representative methods: (1) \textbf{OpenVLA}~\cite{kim2025openvla}, based on Prismatic-7B~\cite{karamcheti2024prismatic} and pretrained on OXE~\cite{oneill2024openx}, autoregressively predicts discrete action tokens;
(2) \textbf{OpenVLA-OFT}~\cite{kim2025fine} instead predicts continuous action chunks through parallel decoding with an $L_1$ objective;
(3) \textbf{UniVLA}~\cite{wang2026univla} unifies vision, language, and action token modeling with video-based world modeling;
and (4) \textbf{T-OSVI}~\cite{dasari2021transformers} combines transformer attention and inverse dynamics learning for demonstration-conditioned action prediction.
Our adapted T-OSVI baseline, denoted T-OSVI$^\dagger$, retains its reference-video sampling strategy while replacing the visual and action prediction modules.

\textbf{Results.}
All models are trained or fine-tuned using the generated training data described in Sec.~\ref{sec:hit_bench} and evaluated in simulation and real-world environments.
As shown in Tables~\ref{tab:sim_success_rates} and~\ref{tab:real_success_rates}, DIG achieves the highest aggregate success rates on both seen and unseen tasks in both settings.
OpenVLA, OpenVLA-OFT, and UniVLA achieve moderate success on seen tasks but decline substantially on unseen tasks, indicating limited transfer beyond their downstream training tasks.

DIG also outperforms T-OSVI, which conditions action generation on frames sampled across the demonstration video, on both seen and unseen tasks.
These results suggest that DIG uses demonstration context more effectively to guide task execution, supporting its ability to learn unseen tasks from a single human demonstration.

\subsection{Efficiency and Effectiveness of Data Generation}
\label{sec:data_generation_efficiency}

To answer \textbf{Q2}, we compare the average time required to obtain a robot demonstration through manual collection and the proposed pipeline.
We also evaluate how the data source and the number of training demonstrations affect policy success rates.

\textbf{Experiment setup.}
Efficiency is measured by average time per demonstration on the seen task of placing a shovel in a basket.
Manual collection uses SpaceMouse~\cite{dhat2024using} to teleoperate the robot, whereas the proposed pipeline runs on two NVIDIA A800 GPUs, each running four concurrent generation processes.

\begin{table*}[!t]
\centering
\caption{Success rates (\%) on unseen tasks under different reference-video configurations.}
\label{tab:ablation}
\begingroup
\small
\setlength{\tabcolsep}{1.5pt}
\renewcommand{\arraystretch}{1.0}
\renewcommand{\tabularxcolumn}[1]{m{#1}}
\begin{tabularx}{\textwidth}{@{}>{\centering\arraybackslash}m{0.25\textwidth}*{8}{>{\centering\arraybackslash}X}>{\centering\arraybackslash}m{0.09\textwidth}@{}}
\toprule
Methods & \cellcolor{red!15}\shortstack[c]{Pour bowl\\to plate} & \cellcolor{red!15}\shortstack[c]{Close\\basket} & \cellcolor{red!15}\shortstack[c]{Flip\\block} & \cellcolor{red!15}\shortstack[c]{Pick\\car} & \cellcolor{red!15}\shortstack[c]{Push} & \cellcolor{red!15}\shortstack[c]{Stack\\block} & \cellcolor{red!15}\shortstack[c]{Stir\\plate} & \cellcolor{red!15}\shortstack[c]{Wipe\\tray} & \cellcolor{red!15}\shortstack[c]{Overall} \\
\midrule
No reference video & 40.0 & 55.0 & 15.0 & 25.0 & 0.0 & 45.0 & 50.0 & 45.0 & 34.4 \\
Global sparse sampling & \textbf{80.0} & 50.0 & 25.0 & 45.0 & 0.0 & 40.0 & 50.0 & 40.0 & 41.2 \\
Timestamp-based windowing & 5.0 & 50.0 & 15.0 & 30.0 & 0.0 & 50.0 & 30.0 & 50.0 & 28.7 \\
\rowcolor{gray!25}\textbf{Ours} & 55.0 & \textbf{75.0} & \textbf{65.0} & \textbf{80.0} & \textbf{55.0} & \textbf{55.0} & \textbf{60.0} & \textbf{85.0} & \textbf{66.3} \\
\bottomrule
\end{tabularx}
\par
\endgroup
\end{table*}

For data effectiveness on the same task, we collect 200 teleoperated demonstrations and generate 1,500 demonstrations.
We compare success rates of models trained separately on 100 or 200 teleoperated demonstrations, or on 100, 200, 800, or 1,500 generated demonstrations.

\textbf{Results.}
Using two NVIDIA A800 GPUs with four concurrent processes per GPU, the pipeline averages 3.7 seconds per demonstration, achieving a data collection rate approximately 13.6 times that of manual collection (Fig.~\ref{fig:data_robustness}(a)).
This efficiency allows the pipeline to generate larger, visually diverse demonstration datasets in substantially less time.

For data effectiveness, Fig.~\ref{fig:data_robustness}(b) shows that policy success rates increase steadily from 25\% to 90\% as the number of generated demonstrations grows from 100 to 1,500.
With 1,500 generated demonstrations, the policy approaches the 95\% success rate achieved using 200 teleoperated demonstrations.
These results demonstrate the effectiveness of the generated demonstrations for policy training, with success rates improving as more generated data are used.

\subsection{Robustness Analysis}
\label{sec:robustness_analysis}

To answer \textbf{Q3}, we evaluate policy robustness under changes in lighting, scene appearance, and camera viewpoint.

\textbf{Experiment setup.}
Using the datasets constructed in Sec.~\ref{sec:data_generation_efficiency}, we train two instances of the same policy on the task of placing a shovel in a basket.
One is trained on 200 human-teleoperated demonstrations, and the other on 1,500 demonstrations produced by the proposed pipeline.
We compare their success rates under three variants each of lighting, scene appearance, and camera viewpoint, keeping the manipulation objective unchanged (Fig.~\ref{fig:data_robustness}(c)).

\textbf{Results.}
As shown in Fig.~\ref{fig:data_robustness}(d), the policy trained on our generated demonstrations maintains robust task performance across the tested lighting, scene, and camera-viewpoint variations.
In contrast, the policy trained on human-teleoperated demonstrations exhibits pronounced performance degradation under these visual changes.
These results support the effectiveness of our generated training data in improving policy robustness to visual variations and sustaining task execution across diverse evaluation conditions.

\subsection{Ablation Analysis}
\label{sec:ablation_analysis}

To answer \textbf{Q4}, we ablate dynamic demonstration windowing to assess how reference-video availability and temporal selection affect task success rates.

\textbf{Experiment setup.}
The proposed mechanism is compared with three alternative reference video configurations: (1) \textbf{No reference video.} Visual demonstration context is omitted from the policy input.
(2) \textbf{Global sparse sampling.} During training, one frame is randomly sampled from each of four approximately equal temporal intervals, preserving temporal order and providing global context independently of robot progress.
(3) \textbf{Timestamp-based windowing.} Four consecutive reference frames, $[k,k+1,k+2,k+3]$, are selected using the robot's current frame index $k$.
Near the video end, the final four frames are used; shorter videos are padded by repeating the last frame.
This variant omits both progress-based alignment and the next-window frame-index prediction objective.
Both reference-conditioned alternatives use four temporal samples, matching the proposed window.

\textbf{Results.}
Table~\ref{tab:ablation} compares policy performance under different reference-video configurations.
Removing the reference video substantially reduces the success rate, highlighting the importance of demonstration context for task execution.
However, providing reference frames does not necessarily improve performance: timestamp-based windowing performs even worse than the no-reference variant.
This degradation suggests that differences in execution speed between human demonstrations and robot trajectories can cause frame-index-based selection to introduce mismatched context, hindering rather than guiding action generation.
Although global sparse sampling provides broader coverage of the demonstration, it remains less effective than our dynamic demonstration windowing.
Together, these comparisons indicate that effective demonstration conditioning requires not only access to reference information but also its correspondence with the robot's current execution stage.

\section{Conclusion}
\label{sec:conclusion}

In this paper, we present DIG, a framework that dynamically grounds human demonstrations in robot execution for in-context robot learning.
Our pipeline generates 191,621 visually diverse human--robot demonstration pairs from 6,388 self-collected human videos, establishing task and progress correspondences across visual variations.
Trained on these pairs, DIG predicts reference positions corresponding to subsequent robot states and dynamically updates a local demonstration window to provide stage-relevant context for action generation.
We further introduce HIT-Bench, a unified simulation and real-world benchmark with 69,585 simulated training pairs, to evaluate task generalization and human-to-robot skill transfer across visual and embodiment differences.
DIG outperforms the evaluated baselines, achieving unseen-task success rates of 66.3\% in simulation and 65.6\% in the real world.
These results support the effectiveness of visually diverse paired data and dynamic demonstration grounding for learning new manipulation skills from a single human video.

\par

\clearpage
\appendix
\setcounter{figure}{0}
\setcounter{table}{0}
\setcounter{equation}{0}
\renewcommand{\theHfigure}{supp.\arabic{figure}}
\renewcommand{\theHtable}{supp.\arabic{table}}
\renewcommand{\theHequation}{supp.\arabic{equation}}

\twocolumn[{%
  \centering
  \pdfbookmark[0]{Appendix}{supplementary}
  {\Large\bfseries \thetitle\par}
  \vspace{0.5em}
  {\large\bfseries Appendix\par}
  \vspace{1em}
  \begin{minipage}{\textwidth}
    \normalsize
    \centering
    \includegraphics[width=\linewidth]{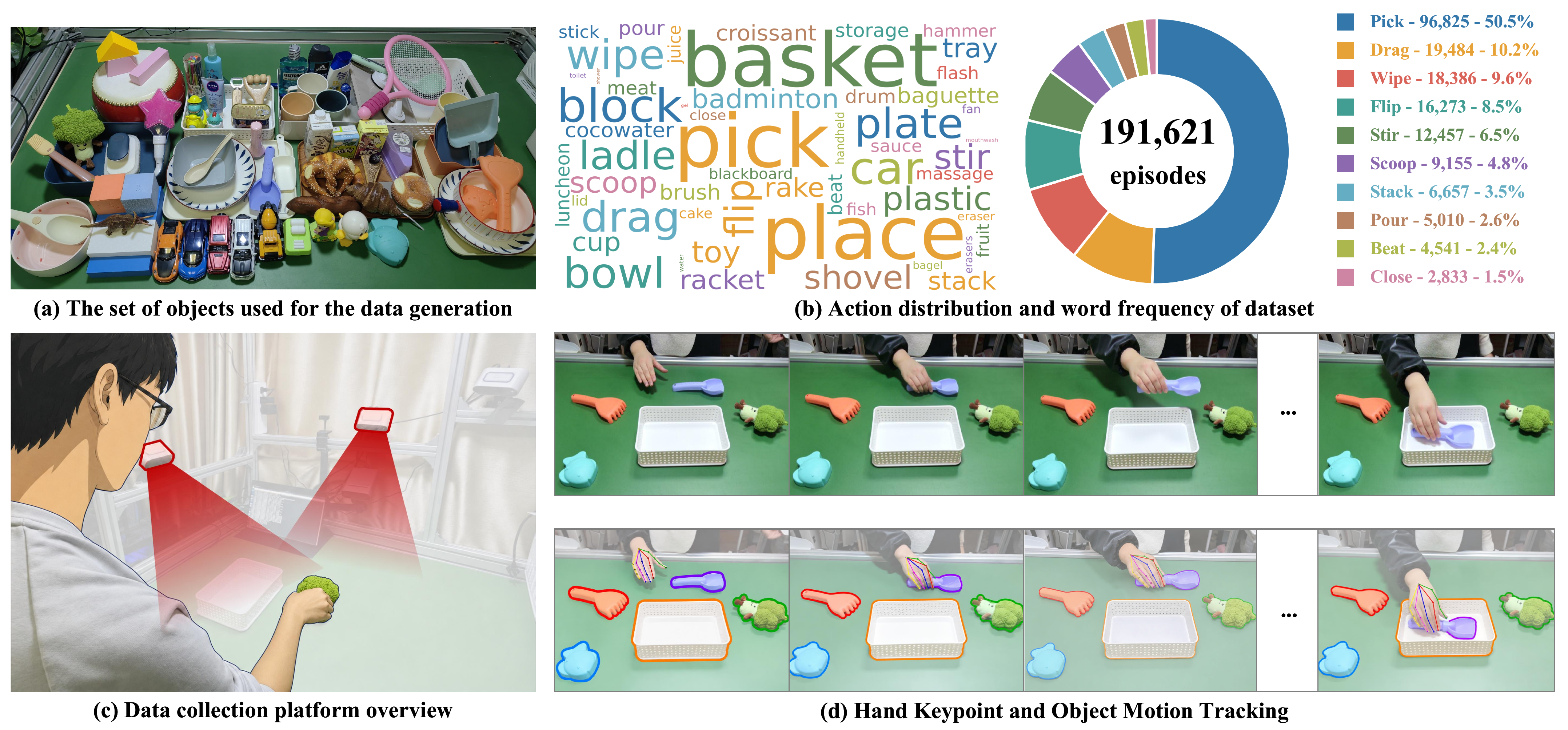}
    \captionsetup{hypcap=false,skip=0pt}
    \captionof{figure}{Overview of data collection and generation.
    (a) Objects used for data generation.
    (b) Word frequencies and action distribution across 191,621 generated human--robot demonstration pairs.
    (c) Multi-view human demonstration collection setup.
    (d) Example of hand keypoint and object motion tracking.}
    \label{fig:supp_data_overview}
  \end{minipage}\par
  \vspace{8pt}%
}]

\section{Notations}
\label{sec:supp_notations}
We provide a summary of the key notations in the full text in Table~\ref{tab:supp_notations}.

\section{Discussion and Limitations}
\label{sec:supp_limitations}

\textbf{Task coverage and complexity.}
Although the dataset spans multiple objects and task types, the current pipeline is primarily validated on relatively short manipulation tasks with a single grasp phase.
Long-horizon tasks involving repeated grasping or multiple interaction stages remain outside the scope of the present evaluation.
Extending data generation and progress alignment to these settings is an important direction for future work.

\begin{samepage}
\textbf{Evaluation coverage.}
HIT-Bench includes seen and unseen tasks, complemented by experiments under visual variations.
However, these evaluations do not systematically isolate different forms of variation within each task.
Future evaluation could introduce controlled changes in object layouts, object instances, and functional substitutes while preserving the task objective.
Such tests would help distinguish reproduction of familiar manipulation patterns from transfer of the demonstrated task intent.
\par
\end{samepage}

\begin{table}[!t]
\begin{minipage}{\columnwidth}
\captionsetup{hypcap=false}
\captionof{table}{Notation Table}
\label{tab:supp_notations}
\small
\setlength{\tabcolsep}{3pt}
\renewcommand{\arraystretch}{1.0}
\begin{tabularx}{\linewidth}{@{}>{\raggedright\arraybackslash}p{0.20\linewidth}|>{\raggedright\arraybackslash}X@{}}
\toprule
\textbf{Notation} & \textbf{Description} \\
\midrule
\multicolumn{2}{@{}l@{}}{\textit{Geometry and Scene Reconstruction}} \\
$\mathbf J_t$ & 3D hand keypoints \\
$\mathcal P_O$ & Manipulated object's point cloud \\
${}^{A}\mathbf T_B$ & Rigid transformation from frame $B$ to $A$ \\
$n_{\mathrm{in}}(\mathbf T)$, $n_{\mathrm{col}}(\mathbf T)$ & Object point counts inside the jaw opening and intersecting the gripper body \\
$t_g$, $\mathcal T_g$ & Grasp instant and grasp-maintenance interval \\
$\mathbf q_s$ & Robot joint configuration \\
$\mathcal G_s$ & Composed Gaussian scene at frame $s$ \\
\midrule
\multicolumn{2}{@{}l@{}}{\textit{Progress Alignment}} \\
$N_e$, $N_{\mathrm{ref}}$ & Demonstration and common-reference frame counts \\
$d_e(t)$, $d_{\mathrm{ref}}(t)$ & Demonstration and reference interaction distances \\
$\phi_e^{*}$ & Optimal frame mapping to the common reference \\
$p_e(t)$ & Aligned progress; $e\in\{H,R\}$ denotes human or robot \\
\midrule
\multicolumn{2}{@{}l@{}}{\textit{Dynamic Demonstration Grounding}} \\
$V^H$, $I_j^H$ & Human demonstration and its $j$-th frame \\
$\mathbf o_t$, $\mathbf s_t$, $c$ & Robot observation, proprioceptive state, and instruction \\
$\mathcal W_t$, $K$ & Local window and temporal sample count \\
$r_{t,k}$ & Original frame index of window sample $k$ \\
$j_u$ & Human frame aligned with robot frame $u$ \\
$\kappa$ & Sampled current-anchor position in the window \\
$k_t^{*}$, $\hat{k}_t$ & Target and predicted window indices for the future robot state \\
$\hat{j}_{t+h}$ & Predicted reference index in the original video \\
\midrule
\multicolumn{2}{@{}l@{}}{\textit{Representation and Training}} \\
$\widetilde{\mathbf x}$ & Input multimodal token sequence \\
$\mathcal S$, $y_i$, $w_i$ & Supervised positions, target token, and loss weight \\
$\mathbf H_t^{(\ell)}$, $\mathcal L$ & Layer-$\ell$ hidden states and selected fusion layers \\
$\mathbf F_t$, $\mathbf F_t^v$, $\mathbf F_t^c$ & Fused features and their visual and language components \\
$\mathbf a_t$, $\mathbf A_t$ & Single action and action chunk \\
$h$, $d_a$ & Action horizon and dimension \\
$\mathbf A_t^\tau$, $\widehat{\mathbf A}_t$ & Noisy and predicted clean action chunks \\
$\tau$, $\boldsymbol\epsilon$ & Noise interpolation parameter and Gaussian noise \\
$\mathcal L_{\mathrm{tok}}$ & Weighted token prediction loss \\
$\mathcal L_{\mathrm{act}}$ & Action prediction loss \\
$\lambda_a$ & Action loss weight in the joint objective \\
\bottomrule
\end{tabularx}
\end{minipage}

\end{table}

\section{Dataset Details}
\label{sec:supp_dataset_details}

\textbf{Objects and task diversity.}
Figure~\ref{fig:supp_data_overview}(a) provides an overview of the 72 objects used in our dataset, spanning diverse shapes, appearances, and functional roles.
These objects are used in 136 manipulation tasks covering ten action categories: picking, dragging, wiping, flipping, stirring, scooping, stacking, pouring, beating, and closing.
Figure~\ref{fig:supp_data_overview}(b) summarizes this diversity through a word cloud of task-related terms and the action-category distribution of the 191,621 generated human--robot demonstration pairs.

\textbf{Human demonstration collection.}
As illustrated in Figure~\ref{fig:supp_data_overview}(c), the collection platform uses two Orbbec Femto Bolt cameras to record human manipulation from two viewpoints.
The recordings capture hand--object interactions throughout each demonstration and provide the source videos for paired data generation.
In total, we collect 6,388 human demonstration videos, which serve as the common source for generating robot demonstrations through Gaussian rendering and simulator-based execution and rendering.

\textbf{Hand and object tracking.}
Figure~\ref{fig:supp_data_overview}(d) illustrates the extraction of hand keypoints and object motion from the recorded demonstrations.
HaMeR estimates 3D hand keypoints, while FoundationPose tracks the manipulated object's pose using its mesh reconstructed with TRELLIS.
Together, these estimates describe the evolving hand--object relationship and support the motion retargeting and progress alignment introduced in the main paper.

\section{Additional Analysis of Reference Attention}
\label{sec:supp_additional_experiments}
\label{sec:supp_reference_attention}

To complement the success-rate ablation in the main paper, we examine how reference-selection strategies affect attention allocation to human demonstrations.
We compare DIG with global sparse sampling and timestamp-based windowing.
Each model is evaluated on eight unseen tasks with five episodes per task.

At each prediction step, we extract self-attention from the backbone's final layer and measure the fraction assigned to reference tokens by observation-related query positions:
\begin{equation}
\rho_{\mathrm{img}}=
\frac{1}{M|\mathcal Q_{\mathrm{obs}}|}
\sum_{m=1}^{M}\sum_{i\in\mathcal Q_{\mathrm{obs}}}
\sum_{j\in\mathcal R}\alpha_{ij}^{(m)},
\label{eq:supp_reference_attention}
\end{equation}
where $M$ is the number of attention heads, $\alpha_{ij}^{(m)}$ is the attention weight from query $i$ to key $j$, and $\mathcal R$ contains reference-video tokens, including their formatting tokens.
The query set $\mathcal Q_{\mathrm{obs}}$ includes token positions corresponding to the current observation, positions designated for future-observation prediction, and the observation-end marker.
The positions designated for future-observation prediction contain copies of the current-observation tokens rather than ground-truth future tokens.
Scores are first averaged within each episode and then across episodes with equal weights.

As shown in Figure~\ref{fig:supp_reference_attention}(a), DIG assigns the highest attention share to the reference region, followed by global sparse sampling and timestamp-based windowing.
DIG reaches 54.69\%, exceeding global sparse sampling by 16.77 percentage points; the same ordering holds across all eight tasks.
These results complement the success-rate analysis by showing greater allocation of observation-related attention to human demonstrations under DIG.

Figure~\ref{fig:supp_reference_attention}(b) illustrates a potential explanation for the lower attention under timestamp-based windowing.
Human demonstrations and robot executions can differ in speed and phase duration, so matching temporal indices may retrieve frames from different task stages.
Such mismatches can reduce the relevance of the selected reference context to the current robot state.
Global sparse sampling covers the full demonstration, whereas DIG dynamically updates a local window using predicted reference positions.
These descriptive measurements do not establish correct semantic use or the causal effect of reference selection.

\begin{figure*}[!t]
\input{figures/supp_reference_attention}
\end{figure*}

\section{Implementation Details}
\label{sec:supp_implementation}

\subsection{Training Details}
\label{sec:supp_training}

DIG uses an Emu3 backbone with 32 transformer layers, a hidden dimension of 4,096, and 32 attention heads, initialized from the pretrained UniVLA checkpoint.
Hidden representations from layers 11, 22, and 32 are fused to condition the action expert, which consists of 16 transformer layers with a hidden dimension of 1,024 and 16 attention heads.
Both the action and proprioceptive state representations are eight-dimensional.
The backbone and action expert are jointly optimized, while the pretrained visual tokenizer remains frozen.

Each training sample includes a human demonstration window with four temporal samples and robot observations from two camera views.
Reference and observation images are processed with a target pixel budget of $112\times112$.
The model jointly learns future-observation token prediction, reference-index prediction, and continuous action prediction.
Visual and reference-index tokens receive loss weights of 1 and 3, respectively, and the action loss weight is set to $\lambda_a=5$.
Language instructions are omitted with a probability of 0.50 during training.

Training uses AdamW for 600,000 optimization steps with a global batch size of 16, a peak learning rate of $8\times10^{-5}$, and a weight decay of 0.1.
A cosine learning-rate schedule is configured with a minimum learning rate of $5\times10^{-6}$.

\subsection{Training Data and Task Splits}
\label{sec:supp_task_splits}

Our dataset comprises 136 manipulation tasks.
Eight tasks are held out for unseen-task evaluation, and all data associated with these tasks are excluded from training.
The remaining 128 tasks constitute the training task set, from which six tasks are selected for seen-task evaluation.
This split distinguishes execution on tasks represented during training from adaptation to held-out tasks using human demonstrations.

The held-out tasks cover three forms of generalization:
\textbf{(1) unseen action categories}, where the required operation is absent from training;
\textbf{(2) unseen object instances}, where a familiar operation involves an object instance absent from training; and
\textbf{(3) unseen action--object combinations}, where the constituent actions and objects are individually represented in training but their task-specific combinations are not.
These distinctions characterize different sources of novelty rather than implying that every unseen task requires an entirely new manipulation skill.
Table~\ref{tab:supp_unseen_tasks} lists the eight held-out tasks and their corresponding generalization types.

\iflatexml\else\noindent\fi\begin{minipage}{\columnwidth}
\captionsetup{hypcap=false}
\captionof{table}{Held-out tasks and generalization types.}
\label{tab:supp_unseen_tasks}
\small
\setlength{\tabcolsep}{4pt}
\renewcommand{\arraystretch}{1.1}
\begin{tabular}{@{}>{\centering\arraybackslash}m{0.60\linewidth}>{\centering\arraybackslash}m{\dimexpr0.40\linewidth-2\tabcolsep\relax}@{}}
\toprule
\textbf{Task} & \textbf{Type} \\
\midrule
Push the plastic starfish with plastic rack & Unseen action categories \\
\midrule
Close basket with lid\par\smallskip
Flip the block\par\smallskip
Wipe the storage tray & Unseen object instances \\
\midrule
Pick car and place it in basket\par\smallskip
Pour sauce from gray bowl to plate\par\smallskip
Stack block\par\smallskip
Stir the plate & Unseen action--object combinations \\
\bottomrule
\end{tabular}
\end{minipage}
\par

\end{document}